\pdfoutput=1
\documentclass[10pt,twocolumn,letterpaper]{article}
\usepackage[pagenumbers]{cvpr}
\usepackage{array}
\definecolor{cvprblue}{rgb}{0.21,0.49,0.74}
\usepackage[pagebackref,breaklinks,colorlinks,allcolors=cvprblue]{hyperref}
\def\confName{CVPR}
\def\confYear{2027}
\title{ApexHDR: Alternating-Pattern Exposure HDR Video Reconstruction\\via Cross-Exposure Guided Interpolation and Denoising}

\author{Haowen Bai$^{1}$~~
Lilun Deng$^{2}$~~
Yukun Cui$^{2}$~~
Rui Gong$^{1}$~~
\\
Qihao Zhao$^{1}$~~
Konrad Schindler$^{3}$~~
Kim-Hui Yap$^{1}$\thanks{Corresponding authors.}~~~
Zixiang Zhao$^{3}$\footnotemark[1]
\\[1mm]
$^{1}$Nanyang Technological University\quad
$^{2}$Xi'an Jiaotong University\quad
$^{3}$ETH Zurich
\\[1mm]
\texttt{haowen.bai@hotmail.com}
}
\begin{document}
\maketitle

\begin{abstract}

Alternating-exposure video captures one exposure per frame, so each HDR frame must be reconstructed from a reference frame and from neighbors captured at another time and exposure. Most methods align the neighbors to the reference and merge them. They search for correspondences exactly where the reference is clipped or buried in noise, and leave the reference noise to a fusion without a clean candidate at the reference exposure. We propose ApexHDR, which reconstructs each frame in three steps and lets the other exposure guide interpolation and denoising. Cross-exposure guided interpolation synthesizes the missing exposure at the reference time by matching the two same-exposure neighbors against each other, anchored on the reference. Cross-exposure guided denoising then corrects the captured reference with the interpolated frame and the warped neighbors as guides. The interpolated frame and the denoised reference are supervised at their own exposures, so missing content and noise are addressed before a per-pixel fusion weights the candidates. ApexHDR surpasses the published methods on most measures in both the two-exposure and the three-exposure settings.

\end{abstract}

\begin{figure}[t]
  \centering
  \includegraphics[width=\linewidth]{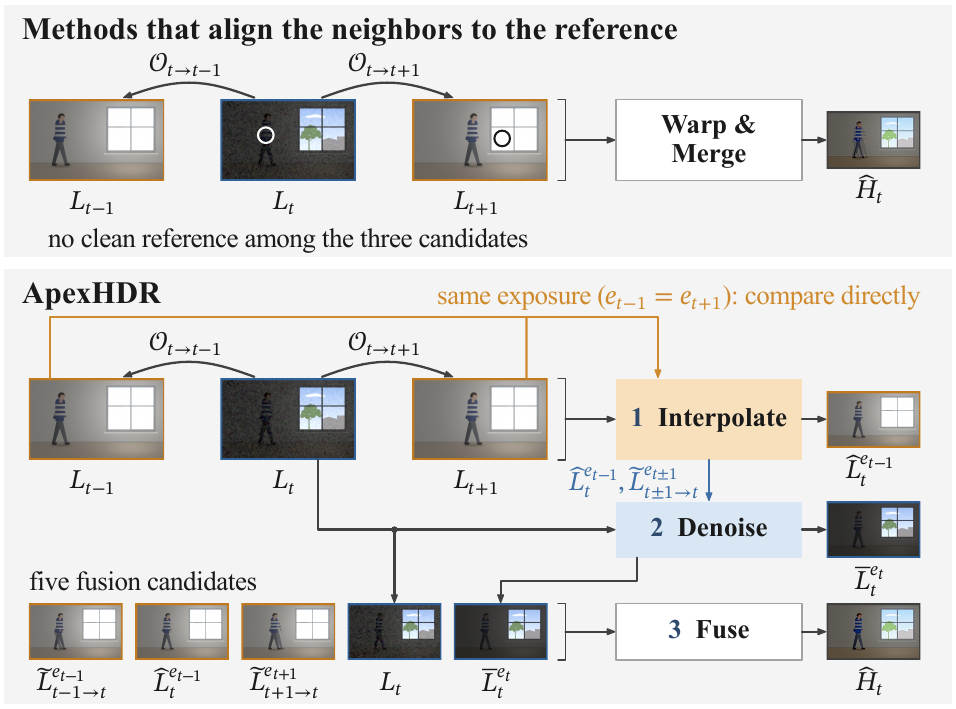}
  \vspace{-1.5em}
  \caption{Methods that align the neighbors to the reference versus ApexHDR. Top: the neighbors are aligned to the reference and merged, with no clean candidate at the reference exposure. Bottom: ApexHDR interpolates the missing exposure from the two neighbors, denoises the reference with the interpolated frame and the warped neighbors, and fuses the five candidates per pixel.}
  \vspace{-1em}
  \label{fig:teaser}
\end{figure}

\section{Introduction}

A bright window and a dim interior can share one video frame, yet no single exposure records both. A practical route to high dynamic range (HDR) video alternates the exposure from frame to frame, and recovers an HDR frame at each time step from the captured frame and its neighbors~\citep{kang2003high,kalantari2013patch,kalantari2019deep}. A short exposure keeps the highlights but buries the shadows in sensor noise, and a long exposure reveals the shadows but clips the highlights. Whatever the reference frame lacks must come from neighbors captured at other times, after the scene has moved, and even the content it records carries noise. Reconstructing one HDR frame therefore involves three tasks: finding the missing content in the neighbors, removing the noise from the recorded content, and combining what the frames provide.

Existing methods recover the missing content in one of two ways. Most align the neighbors to the reference with optical flow or attention and merge the aligned frames~\citep{kalantari2019deep,chen2021hdr,chung2023lan,xu2024hdrflow,shu2024realhdrv,yue2026f2hdr,zhang2026dealthdr}. Others synthesize the missing exposure at the reference time, by warping content from each neighbor~\citep{kalantari2013patch,cui2024exposure} or by interpolating between the two neighbors~\citep{liao2026lrhdr}. Both routes leave the three tasks entangled in one model, whose losses fall on the merged output and, in some methods, on the alignment or the synthesized exposure, but never on a denoised reference at its own exposure.

Two limitations follow from these choices. First, the correspondence search is placed where it is hardest. Methods that align each neighbor to the reference score each match against it, and the clipped highlights and noisy shadows that need the neighbors most offer no texture to match; methods that interpolate between the neighbors avoid this, but lose the anchor that ties the synthesized content to the pixel it should replace. Second, denoising is left to the fusion. None of its candidates is a clean reference at its exposure, and no loss asks for one. Where no neighbor can replace the reference, its noise therefore passes into the output.

The three tasks draw on different evidence and admit different supervision, and this difference is why we separate them. Beyond supplying content for fusion, the other exposure provides evidence for matching and denoising. When the missing content is visible in both same-exposure neighbors, their photometric consistency supports direct matching, while the reference anchors where the matched content lands and adds its own evidence where it has texture; the target is the ground truth rendered at the neighbors' exposure at the reference time. The noise resides in the reference and is lower at the other exposure wherever it is not clipped, so the same content seen in the interpolated frame and the warped neighbors can guide its removal; the target is the ground truth rendered at the reference exposure. Fusion needs only the per-pixel reliability of the candidates. Without these targets, the three tasks remain entangled: the correspondences receive little signal where the reference has no texture, no candidate is asked to be a clean reference, and the fusion weights must compensate for misalignment and noise at once. Handling the tasks in sequence within one jointly trained model lets interpolation and denoising be guided by the other exposure and supervised against their own targets, in the order of dependence: denoising needs the interpolated frame and fusion needs both.

\begin{figure*}[t]
  \centering
  \includegraphics[width=\textwidth]{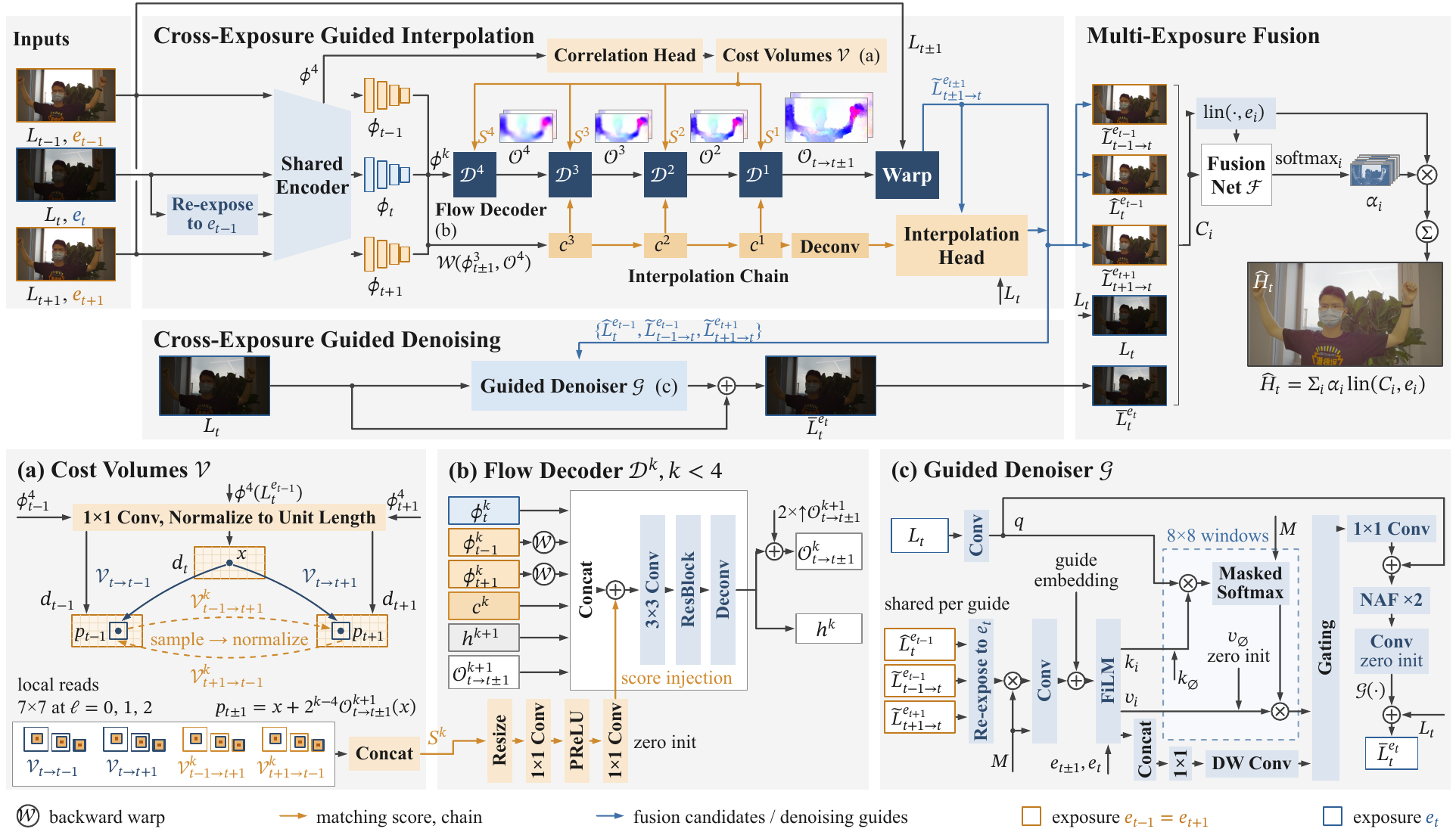}
  \vspace{-2em}
  \caption{Overview of ApexHDR for a two-exposure window. (a) Descriptors, the four cost volumes, and the reads around the endpoints $p_{t\pm1}$ of a reference pixel $x$. (b) The projected scores are added to the decoder input, and the decoder refines the upsampled flows. (c) The Guided Denoiser $\mathcal G$ re-exposes, masks with $M$, and embeds the guides, then reads them with windowed cross-attention using a learned null key $k_\varnothing$ and a zero-initialized null value $v_\varnothing$; the three guides share one chain but are processed separately.}
  \label{fig:adaptive_pipeline}
\end{figure*}

Driven by this analysis, we present ApexHDR, which reconstructs each HDR frame by cross-exposure guided interpolation, cross-exposure guided denoising, and multi-exposure fusion. For interpolation, cost volumes between the two same-exposure neighbors, and between the re-exposed reference and each neighbor, supply matching scores to every level of the flow decoder. Even where the reference offers no texture, the two flow endpoints of a reference pixel are then checked against each other. For denoising, windowed cross-attention lets each reference pixel weight the positions of the interpolated frame and the warped neighbors that show the same content. The interpolated frame and the denoised reference enter the fusion next to the captured reference and the warped neighbors. Figure~\ref{fig:teaser} contrasts ApexHDR with the previous methods, and Fig.~\ref{fig:adaptive_pipeline} shows the three steps.
Our contributions are:
\begin{itemize}
  \item We separate alternating-exposure HDR video reconstruction into cross-exposure guided interpolation, cross-exposure guided denoising, and multi-exposure fusion, so that the interpolated frame and the denoised reference receive their own supervision targets.
  \item We let the other exposure guide both steps. Cost volumes between the same-exposure neighbors, anchored on the reference, inform where the reference has no texture. A directly supervised denoiser, guided by the interpolated frame and the warped neighbors, gives the fusion a denoised candidate at the reference exposure.
  \item On CinematicVideo, DeepHDRVideo, and Real-HDRV, ApexHDR surpasses the published methods on most measures in the two-exposure and three-exposure settings.
\end{itemize}

\section{Related Work}

\subsection{HDR Reconstruction from Multiple Exposures}
Multi-exposure HDR imaging merges a bracket of differently exposed photographs of one scene~\citep{debevec1997recovering,cao2024unsupervised}. Methods align the exposures by optical flow or patch matching~\citep{zimmer2011freehand,sen2012robust,kalantari2017deep}, weight them by attention that measures the agreement with the reference~\citep{yan2019attention,yan2023unified,guan2026editor}, impose re-rendering constraints at the input exposures~\citep{yan2021towards}, train without HDR ground truth~\citep{zhang2024self}, or restore and merge raw brackets in one model~\citep{zhang2025bracketire,zhang2024ntire}. Inverse tone mapping and diffusion models instead infer HDR content from one image or one SDR video~\citep{he2022sdrtv,yao2023bidirectional,he2025beyond,xu2026realrep,guan2025gainmap}. Content clipped at capture is then inferred rather than recorded. Multi-exposure imaging merges one bracket into one image, whereas alternating-exposure video needs an HDR frame at every time step from exposures captured at different times.

Alternating-exposure video~\citep{kang2003high} needs no dedicated sensor such as a spike camera~\citep{zhu2025multilevel,zhu2025timeencoding}. Most learned methods align the neighbors to the reference with optical flow or attention and merge the aligned exposures~\citep{kalantari2019deep,chen2021hdr,chung2023lan,xu2024hdrflow,shu2024realhdrv,guan2025diffusion,zhang2026dealthdr,yue2026f2hdr}. Their correspondences are read from the reference, in the very regions where it is clipped or noisy. Others synthesize the missing exposure at the reference time, by warping content from each neighbor~\citep{kalantari2013patch,cui2024exposure} or by interpolating between the two same-exposure neighbors~\citep{liao2026lrhdr}, and fuse it with the inputs. Learned methods of both routes are trained on synthetic windows and evaluated on real-world datasets with HDR ground truth~\citep{chen2021hdr,shu2024realhdrv,yue2023hdr,yue2025staggered}. ApexHDR takes the second route, but it matches the two neighbors with each other, anchors the matching on the reference, and adds a directly supervised denoised reference to the fusion.

\subsection{Multi-Exposure Image Fusion}
Multi-exposure image fusion weights and combines differently exposed images of one scene into a single displayable image~\citep{mertens2007exposure}, and its learned methods differ in supervision and inputs: adversarial losses~\citep{xu2020mefgan,liu2022agal}, a contrastive loss~\citep{liu2023holoco}, one network for several fusion tasks~\citep{xu2022u2fusion,ma2022swinfusion}, searched architectures and loss weights~\citep{wu2024hybrid,liu2024searching}, text prompts~\citep{liu2025textmef}, any number of inputs~\citep{qu2026free}, a diffusion prior for clipped highlights~\citep{chen2025ultrafusion}, and a Retinex decomposition that exposes the target brightness~\citep{bai2025retinex}. ApexHDR also weights its candidates per pixel, but prepares them for one video frame: the other exposure is interpolated at the reference time, and the reference is denoised before the fusion.

\section{Method}

\subsection{Problem Formulation and Overview}
An alternating-exposure video changes exposure every frame. HDR video reconstruction recovers an HDR frame at every time step from a short window of LDR frames~\citep{kalantari2019deep,chen2021hdr,chung2023lan,xu2024hdrflow,cui2024exposure,liao2026lrhdr}. In our paper, we use three frames for two exposures and five for three. The two-exposure window at time $t$ holds the reference $L^{\,e_t}_t$, captured at exposure $e_t$, and its neighbors $L^{\,e_{t\pm1}}_{t\pm1}$ at the other exposure $e_{t-1}=e_{t+1}$, and the output is the HDR frame at time $t$,
\begin{equation}
  \widehat H_t=f\bigl(L^{\,e_{t-1}}_{t-1},\,L^{\,e_t}_{t},\,L^{\,e_{t+1}}_{t+1}\bigr),
\end{equation}
whose ground truth is $H_t$. We write $\mathrm{lin}(L,e)=\operatorname{clip}(L,0,1)^{\gamma}/e$ for linearizing an LDR frame with its exposure and $\mathrm{render}(H,e)=\operatorname{clip}(eH,0,1)^{1/\gamma}$ for rendering an HDR frame at an exposure, with $\gamma=2.2$. The superscript of an image always gives its exposure, and we write $L_j$ for a captured frame when its exposure is not needed. $\tilde L^{\,e_s}_{s\to t}$ is neighbor $s$ warped to the reference time, $\hat L^{\,e_{t-1}}_t$ is the interpolated frame, and $\bar L^{\,e_t}_t$ is the denoised reference.
The output is a per-pixel weighted average of linearized candidate images, each an LDR image at a declared exposure~\citep{debevec1997recovering,kalantari2019deep}, but the window offers only one candidate at the reference time, the noisy reference itself. ApexHDR reconstructs the frame in three steps (Fig.~\ref{fig:teaser}). The first two steps add candidates at the reference time. Cross-exposure guided interpolation estimates the flows $\mathcal O_{t\to t\pm1}$ from the reference to its neighbors, warps the neighbors to the reference time to obtain $\tilde L^{\,e_{t\pm1}}_{t\pm1\to t}$, and synthesizes the neighbors' exposure at the reference time to obtain the interpolated frame $\hat L^{\,e_{t-1}}_t$ (Section~\ref{sec:backbone}). Cross-exposure guided denoising cleans the reference with these three images as guides, giving $\bar L^{\,e_t}_t$ (Section~\ref{sec:denoise}). Multi-exposure fusion weights the five candidates into $\widehat H_t$ (Section~\ref{sec:fusion}). All stages are trained jointly, with targets at their own exposures for both intermediate images.

\subsection{Cross-Exposure Guided Interpolation}
\label{sec:backbone}

To synthesize the missing exposure at the reference time, a decoder of four levels, $\mathcal D^4,\dots,\mathcal D^1$, estimates the flows $\mathcal O_{t\to t\pm1}$ from coarse to fine. Level $k$ refines the flows $\mathcal O^{k+1}_{t\to t\pm1}$ of the level above, and level four starts from zero. Cost volumes among the three frames inform every level.

\paragraph{Feature extraction.}
We use a shared encoder to extract features of the source frames at four scales,
\begin{equation}
  \begin{aligned}
    \phi^{1:4}_j&=\mathrm{Enc}\bigl([L_j,\ \mathrm{lin}(L_j,e_j)]\bigr),\\
    L_t^{e_{t-1}}&=\mathrm{render}\bigl(\mathrm{lin}(L_t,e_t),e_{t-1}\bigr),
  \end{aligned}
\end{equation}
where the encoder takes each frame together with its linearized version and gives $\phi^{k}_j$ at resolution $2^{-k}$ for $j\in\{t-1,t,t+1\}$. The same encoder also encodes the re-exposed reference $L_t^{e_{t-1}}$ with its linearized version, and the resulting deepest features give the reference descriptor. Re-exposing the reference restores no clipped content, but keeps each reference descriptor anchored to a real pixel.
\paragraph{Cost volumes.}
Three frames give three pairwise relations, and we model all of them. A reference pixel $x$ and its two flow endpoints, $p_{t-1}$ in the previous neighbor and $p_{t+1}$ in the next one, form a triplet; whether it shows one scene point can be checked from the reference to either neighbor and, since the neighbors share an exposure, directly between them. Where the reference is clipped or noisy, the last check still carries information when both neighbors see the scene point. We therefore build cost volumes~\citep{sun2018pwc,teed2020raft,li2023amt} for all three relations and read them at every decoder level. The three frames are first described on the descriptor grid, the coarsest encoder grid at $1/16$ resolution,
\begin{equation}
  d_j(x)=\frac{\mathrm{conv}_{1\times1}(\psi_j)(x)}{\bigl\|\mathrm{conv}_{1\times1}(\psi_j)(x)\bigr\|_2},\qquad j\in\{t-1,t,t+1\}.
\end{equation}
One $1\times1$ projection of the deepest encoder features, normalized to unit length, is shared by the three frames and drawn as the Correlation Head. Here $\psi_{t\pm1}=\phi^{4}_{t\pm1}$, whereas $\psi_t=\phi^{4}(L_t^{e_{t-1}})$ comes from the re-exposed reference, so all three descriptors describe the content at the neighbors' exposure. Only this projection is specific to matching. Two volumes compare the reference with each neighbor, with $x$ on the reference grid and $y$ on the neighbor grid,
\begin{equation}
 \mathcal V_{t\to t\pm1}(x,y)=\langle d_t(x),d_{t\pm1}(y)\rangle,
\end{equation}
where the inner product of two unit-length descriptors is their cosine similarity. Two more volumes compare the same-exposure neighbors in both directions. They are anchored on the reference pixel through its endpoints, so they check whether the two endpoints of $x$ show the same scene point. At level $k$, the descriptor of the previous neighbor at the current endpoint of $x$ is compared with every position $y$ of the next neighbor,
\begin{equation}
  \begin{aligned}
    \mathcal V^{k}_{t-1\to t+1}(x,y)&=\bigl\langle \bar d^{\,k}_{t-1}(x),\,d_{t+1}(y)\bigr\rangle,\\
    \bar d^{\,k}_{t-1}(x)&=\mathrm{normalize}\bigl(d_{t-1}(p_{t-1})\bigr),
  \end{aligned}
  \label{eq:lrvolume}
\end{equation}
where $p_{t-1}=x+2^{k-4}\,\mathcal O^{k+1}_{t\to t-1}(x)$ is the current endpoint of $x$ in the previous neighbor, on the descriptor grid. The incoming flow is resampled from resolution $2^{-k}$ to this grid, with its displacements scaled by $2^{k-4}$, and $d_{t-1}(p_{t-1})$ is sampled bilinearly. An endpoint outside the frame samples a zero descriptor, which scores zero. The reverse volume $\mathcal V^{k}_{t+1\to t-1}$ is defined likewise, sampling $d_{t+1}$ at $p_{t+1}$ and comparing it with $d_{t-1}$. Every volume thus holds a score for each pair of a reference position $x$ and a neighbor position $y$. To read matches at several scales, each volume is average-pooled along its second coordinate into three levels,
\begin{equation}
  \mathcal V^{\ell}(x,y)=\frac{1}{4^{\ell}}\sum_{y'\in B_\ell(y)}\mathcal V(x,y'),\qquad \ell\in\{0,1,2\},
\end{equation}
where $B_\ell(y)$ is the $2^{\ell}\times2^{\ell}$ block of positions that $y$ covers at level $\ell$, so level $0$ is the volume itself and a higher level scores the source descriptor against the mean descriptor of a block. For a neighbor-to-neighbor volume at decoder level $k$, the pooled levels are written $\mathcal V^{k,\ell}$. The reference-to-neighbor volumes are built once per forward pass, and the neighbor-to-neighbor volumes at every decoder level.
\paragraph{Flow decoder.}

At every level, the decoder reads the four cost volumes around the endpoints of the incoming flows. Level $k$ receives $\mathcal O^{k+1}_{t\to t\pm1}$ on the $\phi^{k}$ grid. Its final transposed convolution doubles the resolution, so the residual lives on the finer grid and is added to the upsampled incoming flows,
\begin{equation}
  \mathcal O^{k}_{t\to t\pm1}=2\times{\uparrow}\mathcal O^{k+1}_{t\to t\pm1}+\mathcal D^{k}\bigl(Z^{k},S^{k}\bigr),
\end{equation}
where $\uparrow$ doubles the resolution of a map, the factor $2$ rescales the displacements to the finer grid, and $\mathcal D^{k}$ reads the features $Z^{k}$ and the score tensor $S^{k}$. The level also passes a feature $h^{k}$ to the next level. Its input $Z^{k}$ concatenates the features of the window and the incoming flows,
\begin{equation}
  Z^{k}=\bigl[\phi^{k}_t,\ \mathcal W(\phi^{k}_{t\pm1},\mathcal O^{k+1}_{t\to t\pm1}),\ h^{k+1},\ c^{k},\ \mathcal O^{k+1}_{t\to t\pm1}\bigr],
\end{equation}
where $\mathcal W$ warps an image or a feature map with a flow. The feature $h^{k+1}$ is used for flow estimation and is the output of the level above. The feature $c^{k}$ is used for interpolation and belongs to the Interpolation Chain. Levels two and one update it from the neighbor features warped with the incoming flows and from its value at the level above, and its finest-level output is injected into the Interpolation Head. Level four has no incoming flow and no chain input: $Z^{4}=[\phi^{4}_t,\phi^{4}_{t-1},\phi^{4}_{t+1}]$ and $p_{t\pm1}=x$, and it outputs $\mathcal O^{4}_{t\to t\pm1}$ and $h^{4}$ like every other level. The chain starts at $c^{3}$, from the neighbor features warped with $\mathcal O^{4}_{t\to t\pm1}$, because no flow exists above level four to align them.

\paragraph{Score tensor.}
The score tensor $S^{k}$ gathers matching scores from the four cost volumes, reference to previous, reference to next, previous to next, and next to previous, around the endpoints $p_{t\pm1}$ proposed by the incoming flows. These scores sample each volume in a window around the endpoint in the volume's second frame,
\begin{equation}
  \begin{aligned}
    \bigl[&\mathcal V^{\ell}_{t\to t-1}\bigl(x,\Omega_\ell(p_{t-1})\bigr),\ \mathcal V^{\ell}_{t\to t+1}\bigl(x,\Omega_\ell(p_{t+1})\bigr),\\
    &\mathcal V^{k,\ell}_{t-1\to t+1}\bigl(x,\Omega_\ell(p_{t+1})\bigr),
    \mathcal V^{k,\ell}_{t+1\to t-1}\bigl(x,\Omega_\ell(p_{t-1})\bigr)\bigr],
  \end{aligned}
\end{equation}
for $\ell\in\{0,1,2\}$, where $\Omega_\ell(p)$ is the $7\times7$ window of positions around $2^{-\ell}p$ on the grid of level $\ell$, sampled bilinearly. Here the pyramid level $\ell$ selects the scale of the match, whereas the decoder level $k$ marks the stage of the coarse-to-fine flow refinement. The last two reads use the neighbor-to-neighbor volumes of decoder level $k$, Eq.~(\ref{eq:lrvolume}). The full $S^{k}$ concatenates these reads, the same reads from quality-weighted copies of the volumes, the quality values at the reference pixel and at its endpoints, and the exposure ratios of the window. The quality is low where a captured pixel is clipped or near black. $S^{k}$ is resized from the descriptor grid to the grid of the level and passed through two $1\times1$ convolutions with a PReLU between them, which project it to the channels of $Z^{k}$. The result is added to $Z^{k}$ before the convolutions of the level.

\paragraph{Final flows and Interpolation Head.}

The finest level gives the final flows, which warp the neighbor images to the reference time, and the Interpolation Head synthesizes the missing exposure there,
\[
  \begin{aligned}
    \mathcal O_{t\to t\pm1}&=\mathcal O^{1}_{t\to t\pm1},\\
    \tilde L^{\,e_{t\pm1}}_{t\pm1\to t}&=\mathcal W(L_{t\pm1},\mathcal O_{t\to t\pm1}),\\
    \hat L^{\,e_{t-1}}_t&=\mathrm{Head}\bigl(\tilde L^{\,e_{t-1}}_{t-1\to t},\ \tilde L^{\,e_{t+1}}_{t+1\to t},\ L_t,\ \mathrm{Deconv}(c^{1})\bigr).
  \end{aligned}
\]
The head works on images: it reads the two warped neighbors, the captured reference, and the output of the chain, a three-channel full-resolution map that a transposed convolution produces from $c^{1}$. The interpolated frame and the warped neighbors guide the denoiser and enter the fusion.

\subsection{Cross-Exposure Guided Denoising}
\label{sec:denoise}
The captured reference carries sensor noise, and no other candidate shows its content at exposure $e_t$. Regions that are noisy at the reference exposure are often cleaner at the other exposure, so we use it to denoise the reference. The Guided Denoiser predicts a correction from three guides, the interpolated frame and the two warped neighbors,
\begin{equation}
  \bar L^{\,e_t}_t=L_t+\mathcal G\bigl(L_t,\ \hat L^{\,e_{t-1}}_t,\ \tilde L^{\,e_{t-1}}_{t-1\to t},\ \tilde L^{\,e_{t+1}}_{t+1\to t}\bigr).
\end{equation}
Each guide is re-exposed to $e_t$ for comparison with the reference and multiplied by a mask $M$ that is zero where the guide was saturated at its own exposure.  A convolution embeds the reference, and a shared convolution embeds each masked guide together with its mask. A learned offset identifies each guide. The exposure ratio of the window then modulates each guide embedding. The denoiser lets every reference pixel choose the guide positions it reads from, through windowed cross-attention from the reference to the guides. The reference embedding gives a query $q(x)$ at each pixel, and the guide embeddings give keys $k_i(y)$ and values $v_i(y)$ at each position $y$ of guide $i$. Within the $8\times8$ attention window $\Omega_{\mathrm a}(x)$ that contains $x$, the pixel compares its query with every unmasked key and with one learned null key $k_\varnothing$, and takes the values weighted by the result,
\begin{equation}
  \begin{aligned}
    F(x)&=\sum_{i=1}^{3}\sum_{y\in\Omega_{\mathrm a}(x)} a_i(x,y)\,v_i(y)+a_\varnothing(x)\,v_\varnothing,\\
    a&=\mathrm{softmax}\bigl(\langle q(x),k_i(y)\rangle/\sqrt{m},\ \langle q(x),k_\varnothing\rangle/\sqrt{m}\bigr),
  \end{aligned}
\end{equation}
where $F(x)$ is the output of one head, $m$ its dimension, $a_i(x,y)$ and $a_\varnothing(x)$ are the weights of the guide positions and of the null key, and the softmax runs over the unmasked positions of the three guides and the null key. The learned null key, whose value $v_\varnothing$ starts at zero, is the alternative when no guide fits. In parallel, the concatenated guide embeddings pass through a pointwise projection and a depthwise convolution. The convolutional branch gates the attention output per pixel, and the attention output gates the convolutional features per channel. The gated branches are added, projected, and added to the reference embedding. This pairing of windowed attention with a gated depthwise-convolution branch follows the dual aggregation design of DAT~\citep{chen2023dual}. Two NAFNet blocks~\citep{chen2022simple} refine the sum. A zero-initialized convolution outputs the correction, which makes $\bar L^{\,e_t}_t$ start as $L_t$. The denoiser is supervised with $\mathrm{render}(H_t,e_t)$, and $\bar L^{\,e_t}_t$ enters the fusion next to $L_t$.

\begin{table*}[t]
  \caption{Two-exposure results on CinematicVideo, DeepHDRVideo, and Real-HDRV. \textbf{Bold}: best; \underline{underline}: second best.}
  \vspace{-1em}
  \label{tab:2e}
  \centering
  \footnotesize
  \setlength{\tabcolsep}{3.6pt}
  \begin{tabular}{lccccccccc}
    \toprule
    & \multicolumn{3}{c}{CinematicVideo~\citep{froehlich2014creating}} & \multicolumn{3}{c}{DeepHDRVideo~\citep{chen2021hdr}} & \multicolumn{3}{c}{Real-HDRV~\citep{shu2024realhdrv}} \\
    \cmidrule(lr){2-4}\cmidrule(lr){5-7}\cmidrule(lr){8-10}
    Method & PSNR-$\mu$ & SSIM-$\mu$ & HDR-VDP-2 & PSNR-$\mu$ & SSIM-$\mu$ & HDR-VDP-2 & PSNR-$\mu$ & SSIM-$\mu$ & HDR-VDP-2 \\
    \midrule
    Kalantari19~\citep{kalantari2019deep} & 37.06 & 0.9053 & / & 39.91 & 0.9329 & / & / & / & / \\
    Chen21~\citep{chen2021hdr} & 35.65 & 0.8949 & 74.87 & 43.32 & 0.9551 & 80.22 & 40.79 & 0.9510 & 78.63 \\
    LAN-HDR~\citep{chung2023lan} & 38.22 & 0.9100 & 72.42 & 41.83 & 0.9499 & 78.27 & 39.79 & 0.9448 & 76.96 \\
    HDRFlow~\citep{xu2024hdrflow} & 39.30 & 0.9156 & 74.27 & 43.25 & 0.9520 & 80.28 & 40.28 & 0.9450 & 78.41 \\
    NECHDR~\citep{cui2024exposure} & 40.59 & 0.9241 & / & 43.44 & 0.9558 & / & 40.88 & 0.9518 & / \\
    F2HDR~\citep{yue2026f2hdr} & 39.02 & 0.9185 & 74.24 & \underline{43.87} & 0.9573 & \underline{81.10} & \underline{41.01} & 0.9538 & \underline{79.60} \\
    DeAltHDR~\citep{zhang2026dealthdr} & 40.75 & 0.9245 & / & 43.78 & 0.9572 & / & / & / & / \\
    LRHDR~\citep{liao2026lrhdr} & \underline{41.11} & \underline{0.9274} & \underline{75.23} & 43.49 & \textbf{0.9630} & 80.47 & 39.52 & \underline{0.9582} & 78.00 \\
    \midrule
    ApexHDR (ours) & \textbf{41.69} & \textbf{0.9278} & \textbf{76.23} & \textbf{43.98} & \underline{0.9579} & \textbf{81.16} & \textbf{41.72} & \textbf{0.9590} & \textbf{79.89} \\
    \bottomrule
  \end{tabular}
  \vspace{-1em}
\end{table*}

\subsection{Multi-Exposure Fusion}
\label{sec:fusion}
After interpolation and denoising, five candidates reconstruct the HDR frame. We list them in the order of Fig.~\ref{fig:adaptive_pipeline}:
\begin{equation}
  \begin{gathered}
    \{C_i\}_{i=1}^{5}=\bigl\{\tilde L^{\,e_{t-1}}_{t-1\to t},\ \hat L^{\,e_{t-1}}_t,\ \tilde L^{\,e_{t+1}}_{t+1\to t},\ L^{\,e_t}_t,\ \bar L^{\,e_t}_t\bigr\}.
  \end{gathered}
\end{equation}
We write $e_i$ for the exposure of $C_i$. The candidates are informative in different regions, so the Fusion Net weights them per pixel in linear radiance,
\begin{equation}
  \begin{aligned}
    \widehat H_t(x)&=\sum_{i=1}^{5}\alpha_i(x)\,\mathrm{lin}(C_i,e_i)(x),\\
    \alpha&=\mathrm{softmax}_i\,\mathcal F\bigl([C_i,\mathrm{lin}(C_i,e_i)]_{i=1}^{5}\bigr),
  \end{aligned}
\end{equation}
where $\mathcal F$ reads each candidate in its LDR and linearized forms, and the softmax normalizes the weights at each pixel.

\subsection{Loss Function}

The whole model is trained end to end, with the reconstruction, the flows, the interpolated frame, and the denoised reference supervised jointly by the loss
\begin{align}
    \mathcal L={}&\mathcal L_{\mathrm{rec}}+\lambda_{\mathrm{VDP}}\,\mathcal L_{\mathrm{VDP}}+\lambda_{\mathrm{ssim}}\,\mathcal L_{\mathrm{ssim}}+\lambda_{\mathrm{flow}}\,\mathcal L_{\mathrm{flow}}\nonumber\\
    &+\lambda_{\mathrm{interp}}\,\mathcal L_{\mathrm{interp}}+\lambda_{\mathrm{denoise}}\,\mathcal L_{\mathrm{denoise}}.
\end{align}
Let $T(H)=\log(1+\mu H)/\log(1+\mu)$ be $\mu$-law tone mapping with $\mu=5000$. $\mathcal L_{\mathrm{rec}}$ is a Charbonnier $\ell_1$ term plus a census term between $T(\widehat H_t)$ and $T(H_t)$, and $\mathcal L_{\mathrm{ssim}}$ an SSIM loss on the same pair. $\mathcal L_{\mathrm{flow}}$ supervises both flows photometrically at all four decoder levels with the ground truth,
\begin{equation}
  \mathcal L_{\mathrm{flow}}=\sum_{k=1}^{4}\sum_{s=t\pm1}\bigl\|T(H_t)-T\bigl(\mathcal W(H_s,\mathcal O^{k\uparrow}_{t\to s})\bigr)\bigr\|_{1},
\end{equation}
where $H_s$ is the ground-truth neighbor, $\mathcal O^{k\uparrow}_{t\to s}$ is the flow of level $k$ upsampled to full resolution with its vectors scaled by the same factor, and $\|\cdot\|_1$ is the mean absolute difference. The interpolated frame and the denoised reference are supervised at their own exposures,
\begin{equation}
  \begin{aligned}
    \mathcal L_{\mathrm{interp}}&=\ell_1\bigl(\hat L^{\,e_{t-1}}_t,\mathrm{render}(H_t,e_{t-1})\bigr),\\
    \mathcal L_{\mathrm{denoise}}&=\ell_1\bigl(\bar L^{\,e_t}_t,\mathrm{render}(H_t,e_t)\bigr),
  \end{aligned}
\end{equation}
with $\ell_1$ the same Charbonnier loss as in $\mathcal L_{\mathrm{rec}}$. The term $\mathcal L_{\mathrm{VDP}}$ is a differentiable loss derived from HDR-VDP-2~\citep{mantiuk2011hdrvdp}; its construction is given in the supplement.
\begin{table}[t]
  \caption{Three-exposure results on CinematicVideo and DeepHDRVideo. \textbf{Bold}: best; \underline{underline}: second best. }
  \vspace{-1em}
  \label{tab:3e}
  \centering
  \scriptsize
  \setlength{\tabcolsep}{1.4pt}
  \begin{tabular*}{\linewidth}{@{\extracolsep{\fill}}lcccccc@{}}
    \toprule
    & \multicolumn{3}{c}{CinematicVideo~\citep{froehlich2014creating}} & \multicolumn{3}{c}{DeepHDRVideo~\citep{chen2021hdr}} \\
    \cmidrule(lr){2-4}\cmidrule(lr){5-7}
    Method & PSNR-$\mu$ & SSIM-$\mu$ & HDR-VDP-2 & PSNR-$\mu$ & SSIM-$\mu$ & HDR-VDP-2 \\
    \midrule
    Chen21~\citep{chen2021hdr} & 34.15 & 0.8847 & \underline{70.48} & 39.44 & 0.9569 & 76.19 \\
    LAN-HDR~\citep{chung2023lan} & 35.07 & 0.8695 & 69.04 & 40.48 & 0.9504 & 76.77 \\
    HDRFlow~\citep{xu2024hdrflow} & 36.65 & 0.9055 & 70.13 & 40.56 & 0.9535 & 76.45 \\
    NECHDR~\citep{cui2024exposure} & 37.24 & 0.9102 & / & 40.13 & 0.9550 & / \\
    LRHDR~\citep{liao2026lrhdr} & \underline{37.64} & \underline{0.9120} & 70.40 & \underline{40.93} & \underline{0.9646} & \underline{76.82} \\
    \midrule
    ApexHDR (ours) & \textbf{38.54} & \textbf{0.9148} & \textbf{72.47} & \textbf{41.17} & \textbf{0.9652} & \textbf{77.46} \\
    \bottomrule
  \end{tabular*}
  \vspace{-1em}
\end{table}

\subsection{Three Exposures}

With three exposures, both missing exposures are reconstructed at the reference time. A three-exposure window holds five frames, $\{L_{t-2},\dots,L_{t+2}\}$. The reference $L_t$ has exposure $e_t$, and each missing exposure appears on both sides of it, with $e_{t-2}=e_{t+1}$ and $e_{t-1}=e_{t+2}$. We apply the interpolation step separately to $\{L_{t-2},L_t,L_{t+1}\}$ and to $\{L_{t-1},L_t,L_{t+2}\}$, which gives one interpolated frame per missing exposure at time $t$. Each branch estimates the flows from the reference to its two neighbors, and the branches share their parameters. The denoiser uses both interpolated frames and the four warped neighbors as guides and produces one denoised reference. Fusion weights eight candidates as in Section~\ref{sec:fusion}: the reference, its denoised version, the two interpolated frames, and the four warped neighbors.

\begin{figure*}[t]
  \centering
  \includegraphics[width=\textwidth]{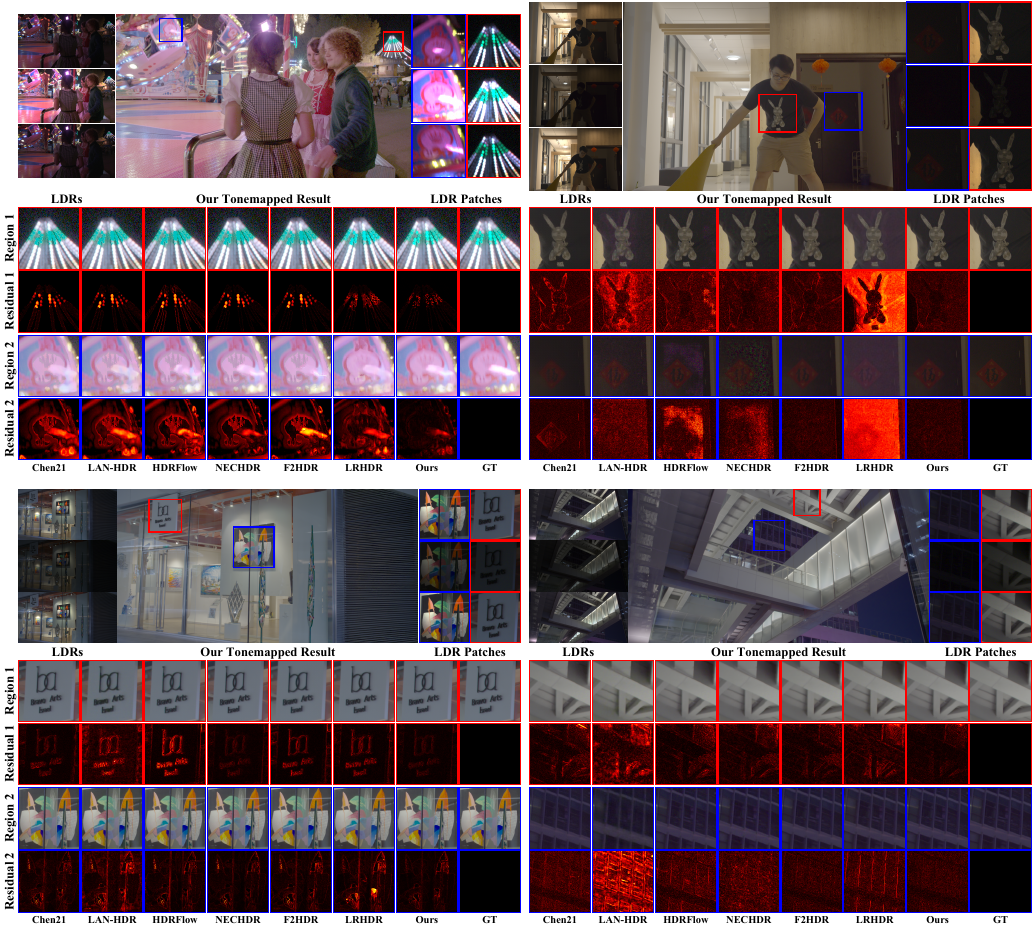}
  \vspace{-2em}
  \caption{Qualitative comparison in the two-exposure setting on CinematicVideo (top left), Real-HDRV (top right), and DeepHDRVideo (bottom). Each example shows the LDR inputs, our tone-mapped result, and two marked regions, where the outputs of all methods are followed by their residuals against the ground truth, normalized by the largest residual in the region (brighter is larger).}
  \label{fig:qualitative}
\end{figure*}

\section{Experiments}

\subsection{Setup}

Following prior work, we train our model on Vimeo-90K~\citep{xue2019video,chen2021hdr} and evaluate on CinematicVideo~\citep{froehlich2014creating,kalantari2019deep}, DeepHDRVideo~\citep{chen2021hdr}, and Real-HDRV~\citep{shu2024realhdrv}. Real-HDRV has only two exposures.
We compare with Kalantari19~\citep{kalantari2019deep}, Chen21~\citep{chen2021hdr}, LAN-HDR~\citep{chung2023lan}, HDRFlow~\citep{xu2024hdrflow}, NECHDR~\citep{cui2024exposure}, F2HDR~\citep{yue2026f2hdr}, DeAltHDR~\citep{zhang2026dealthdr}, and LRHDR~\citep{liao2026lrhdr}, taking their published PSNR-$\mu$ and SSIM-$\mu$ where available and otherwise scoring the outputs of the released models.
We report PSNR and SSIM after $\mu$-law tone mapping with $\mu=5000$ (PSNR-$\mu$, SSIM-$\mu$) and HDR-VDP-2 under the protocol of LRHDR~\citep{liao2026lrhdr}, as detailed in the supplementary material. Methods without released code or weights have no HDR-VDP-2 entry.
We train with Adam for 60 epochs on $256\times256$ crops, in batches of 16 for two exposures and 12 for three. The learning rate starts at $10^{-4}$ and is halved after epoch 50. The loss weights are $\lambda_{\mathrm{ssim}}=0.2$, $\lambda_{\mathrm{flow}}=0.01$, $\lambda_{\mathrm{interp}}=1$, $\lambda_{\mathrm{denoise}}=1$, and $\lambda_{\mathrm{VDP}}=0.002$.

\begin{figure*}[t]
  \centering
  \includegraphics[width=0.8\textwidth]{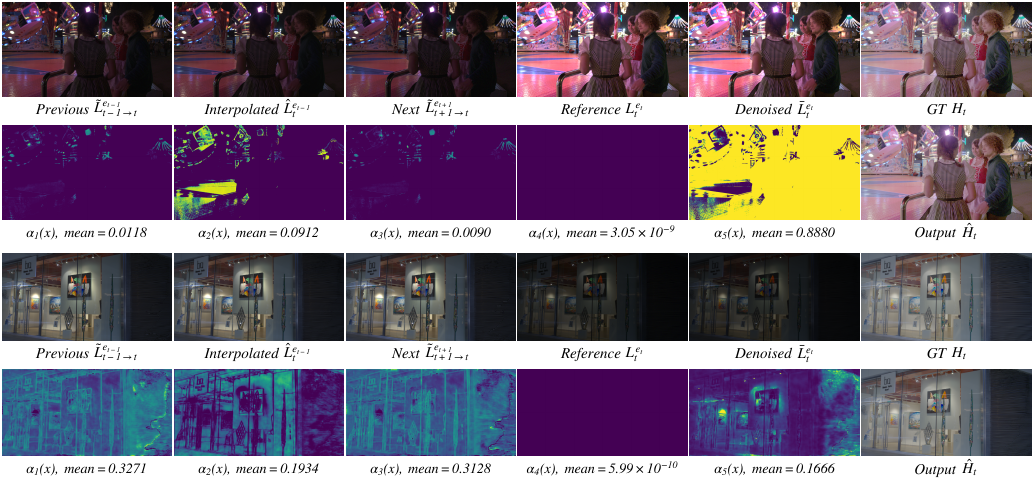}
  \vspace{-1em}
  \caption{Fusion weights for two-exposure windows from Real-HDRV (top) and DeepHDRVideo (bottom). For each window, the first row shows the five candidates and the ground truth, and the second row shows their weights $\alpha_i$ (brighter is larger) and the output.}
  \label{fig:weights}
\end{figure*}

\subsection{Comparison with Published Methods}

ApexHDR obtains the highest PSNR-$\mu$ and HDR-VDP-2 on all three sets (Table~\ref{tab:2e}) and the highest SSIM-$\mu$ except on DeepHDRVideo, where LRHDR leads. Its PSNR-$\mu$ margin over the best compared method is 0.71~dB on Real-HDRV, 0.58~dB on CinematicVideo, and 0.11~dB on DeepHDRVideo. In the examples of Fig.~\ref{fig:qualitative}, several compared methods leave noise in dark regions or shift the colors, whereas ApexHDR stays close to the ground truth.

With three exposures, ApexHDR scores highest on all three metrics for CinematicVideo and DeepHDRVideo (Table~\ref{tab:3e}). On CinematicVideo, it leads LRHDR by 0.90~dB in PSNR-$\mu$ and Chen21 by 1.99 points in HDR-VDP-2. Qualitative results in the three-exposure setting are shown in the supplementary material.

\subsection{Ablation}

We ablate ApexHDR in the two-exposure setting on CinematicVideo and DeepHDRVideo (Table~\ref{tab:ablation}). The interpolation variants remove parts of the cost-volume evidence of Section~\ref{sec:backbone}. The denoising variants remove the Guided Denoiser of Section~\ref{sec:denoise} or its guides, or replace its attention front end, including the convolution branch and gates, by concatenation. The fusion variant regresses the output directly instead of weighting the candidates of Section~\ref{sec:fusion}. Every variant lowers both metrics on both sets. Removing the neighbor-to-neighbor volumes, all cost-volume evidence, or all denoising guides costs about 0.5~dB of PSNR-$\mu$ on CinematicVideo, and the concatenation front end costs the least PSNR-$\mu$ on both sets. Removing the neighbor-to-neighbor volumes alone accounts for most of the loss from removing all cost-volume evidence, so the comparison between the two neighbors matters most. A denoiser that sees only the reference scores below the model without any denoiser in PSNR-$\mu$, which attributes its gain to the guides rather than to added capacity. Direct regression causes the largest drop on every measure. Its PSNR-$\mu$ falls by 1.52~dB on CinematicVideo and 0.89~dB on DeepHDRVideo.

\begin{table}[t]
  \caption{Two-exposure ablation. Variants remove a component ($-$) or replace it ($\rightarrow$). \textbf{Bold}: best; \underline{underline}: second best.}
  \vspace{-1em}
  \label{tab:ablation}
  \centering
  \scriptsize
  \setlength{\tabcolsep}{3pt}
  \begin{tabular}{@{}>{\raggedright\arraybackslash}p{0.45\linewidth}cccc@{}}
    \toprule
    & \multicolumn{2}{c}{CinematicVideo~\citep{froehlich2014creating}} & \multicolumn{2}{c}{DeepHDRVideo~\citep{chen2021hdr}} \\
    \cmidrule(lr){2-3}\cmidrule(lr){4-5}
    Variant & PSNR-$\mu$ & SSIM-$\mu$ & PSNR-$\mu$ & SSIM-$\mu$ \\
    \midrule
    Full model & \textbf{41.69} & \textbf{0.9278} & \textbf{43.98} & \textbf{0.9579} \\
    \midrule
    \multicolumn{5}{@{}l}{\emph{Interpolation}} \\
    $-$ neighbor-to-neighbor volumes & 41.17 & 0.9258 & 43.77 & \underline{0.9574} \\
    $-$ all cost-volume evidence & 41.12 & 0.9255 & 43.64 & 0.9533 \\
    \midrule
    \multicolumn{5}{@{}l}{\emph{Denoising}} \\
    $-$ denoiser & 41.26 & 0.9247 & 43.66 & 0.9526 \\
    denoising front end $\rightarrow$ concatenation & \underline{41.52} & \underline{0.9269} & \underline{43.84} & 0.9573 \\
    $-$ all guides (reference only) & 41.13 & 0.9258 & 43.59 & 0.9534 \\
    \midrule
    \multicolumn{5}{@{}l}{\emph{Fusion}} \\
    weighted fusion $\rightarrow$ direct regression & 40.17 & 0.9208 & 43.09 & 0.9502 \\
    \bottomrule
  \end{tabular}
\end{table}

\subsection{Fusion Weights}
The Fusion Net relies mainly on the denoised reference and the interpolated frame, the two images supervised at their own exposures. On all three sets, these two candidates receive most of the mean weight $\alpha_i$ in Table~\ref{tab:2e_candidate_weights}, the neighbor candidates little, and the captured reference less than $10^{-4}$. Fig.~\ref{fig:weights} shows the weight maps of two windows. These weights support the design: the output draws almost entirely on the two candidates that the first two steps add and supervise, and the denoised reference replaces the captured one.

\begin{table}[t]
    \centering
    \caption{Mean fusion weight $\alpha_i$ of each candidate (two exposures).}
    \vspace{-1em}
    \label{tab:2e_candidate_weights}
    \setlength{\tabcolsep}{3pt}
    \resizebox{\columnwidth}{!}{%
        \begin{tabular}{lccccc}
            \toprule
            Dataset & Reference & Previous & Interpolated & Next & Denoised \\
            \midrule
            CinematicVideo & 0.0000 & 0.0636 & 0.1705 & 0.0605 & 0.7054 \\
            DeepHDRVideo   & 0.0000 & 0.0506 & 0.2896 & 0.0593 & 0.6006 \\
            Real-HDRV      & 0.0000 & 0.0380 & 0.2663 & 0.0388 & 0.6569 \\
            \bottomrule
        \end{tabular}%
    }
\end{table}

\subsection{Model Complexity}
ApexHDR has about as many parameters as NECHDR, whose encoder and decoder it inherits, and about one fifth more counted computation (Table~\ref{tab:complexity}). Its counted computation is still lower than that of the methods that run a frozen optical-flow or frame-interpolation network at inference. Parameter counts include the frozen networks used at inference, and the trainable part is listed separately. We count FLOPs on the released code with PyTorch's FLOP counter, excluding bilinear warping and deformable convolutions. Each multiply--accumulate counts as two FLOPs.
\begin{table}[t]
  \caption{Complexity per two-exposure window at $1280\times720$.}
  \vspace{-1em}
  \label{tab:complexity}
  \centering
  \footnotesize
  \setlength{\tabcolsep}{2.5pt}
  \begin{tabular*}{\linewidth}{@{\extracolsep{\fill}}lcccc@{}}
    \toprule
    Method & Params (M) & Trainable (M) & GFLOPs & GMACs \\
    \midrule
    Kalantari19~\citep{kalantari2019deep} & 9.0 & / & / & / \\
    Chen21~\citep{chen2021hdr} & 6.4 & 5.5 & 3119 & 1560 \\
    LAN-HDR~\citep{chung2023lan} & 7.3 & 7.3 & 2826 & 1413 \\
    HDRFlow~\citep{xu2024hdrflow} & 3.3 & 3.3 & 174 & 87 \\
    NECHDR~\citep{cui2024exposure} & 8.8 & 8.8 & 811 & 406 \\
    F2HDR~\citep{yue2026f2hdr} & 21.1 & 1.5 & 5284 & 2642 \\
    LRHDR~\citep{liao2026lrhdr} & 41.2 & 6.7 & 6083 & 3042 \\
    ApexHDR (ours) & 8.6 & 8.6 & 969 & 485 \\
    \bottomrule
    \vspace{-1em}
  \end{tabular*}
  \vspace{-1em}
\end{table}
\section{Conclusion}

We presented ApexHDR, which recovers the missing and the noisy content of the reference frame in separate guided steps. The separation follows from where the evidence lies: the missing content is matched between the two same-exposure neighbors and anchored on the reference, and the noise is reduced with the same content seen at the other exposure. {Both intermediate images are supervised at their own exposures before the fusion.} ApexHDR surpassed the published methods on most measures. {The ablation points the same way: the denoiser brings little unless guided by the other exposure.} The other exposure thus guides how the content is matched and denoised, not only what is fused.

{
  \small
  \bibliographystyle{ieeenat_fullname}
  \bibliography{adaptive_exposure/references}
}

\end{document}